\documentclass{article}
\usepackage{arxiv}
\usepackage{fontspec}
\usepackage{xeCJK}
\xeCJKsetup{CJKspace=true}
\setCJKmonofont{UnDotum.ttf}[
  BoldFont=UnDotumBold.ttf,
  Scale=0.84
]
\usepackage{amsmath,amssymb,amsfonts}
\usepackage{graphicx}
\usepackage{microtype}
\usepackage{hyperref}
\usepackage[noadjust]{cite}
\usepackage{placeins}
\usepackage[font=small,labelfont=bf]{caption}
\usepackage[most]{tcolorbox}

\hypersetup{
  colorlinks=true,
  linkcolor=black,
  citecolor=black,
  urlcolor=blue!60!black,
  pdftitle={SPARK: From foundation-model representations to controllable feedback for creative ideation},
  pdfauthor={Jung Han Shin, Sang Ah Lee, and Soyeon Jun}
}

\renewcommand{\headeright}{Preprint}
\renewcommand{\undertitle}{Preprint}
\renewcommand{\shorttitle}{SPARK: From foundation-model representations to controllable feedback}

\newtcolorbox{promptbox}[1]{
  breakable,
  colback=white,
  colframe=black!35,
  arc=0pt,
  boxrule=0.45pt,
  left=8pt,right=8pt,top=6pt,bottom=6pt,
  before skip=7pt,after skip=7pt,
  title={\small\bfseries #1},
  coltitle=black,
  colbacktitle=black!5,
  fontupper=\raggedright\ttfamily\footnotesize\linespread{1.08}\selectfont
}

\title{SPARK: From foundation-model representations to controllable feedback for creative ideation}
\author{
  Jung Han Shin\textsuperscript{1},
  Sang Ah Lee\textsuperscript{1,2$\dagger$}, and
  Soyeon Jun\textsuperscript{3$\dagger$} \\
  \textsuperscript{1}Department of Brain and Cognitive Sciences, Seoul National University \\
  \textsuperscript{2}Institute for Data Innovation in Science, Seoul National University \\
  \textsuperscript{3}Neuroscience Research Institute, Seoul National University Medical Research Center \\
  Seoul, Republic of Korea \quad (\textsuperscript{$\dagger$}Corresponding authors)
}

\begin{document}
\maketitle

\begin{abstract}
Language models can evaluate open-ended human ideas, but interpreting the internal features behind those evaluations and turning them into controllable feedback remains an open challenge. We introduce SPARK (Sparse-autoencoder Probing for Actionable Representation Keys), a framework that converts a frozen foundation-model readout into a cue selector adapted to a user's prior ideas without fine-tuning. SPARK scores ongoing ideas from dense representations and projects readout weights onto frozen sparse autoencoder (SAE) features. A reference coactivation graph then links active history features to inactive targets to retrieve concrete example cues. In the Alternative Uses Task (AUT), SPARK predicts human originality, separates cues targeting higher versus lower originality (positive versus negative cues), and delivers requested target features. These effects replicate across two model families and extend to word association tasks and short-story writing. Across three human experiments, real-time scoring raised originality, and directional SPARK cues improved the experience of exploration. Varying connection strength to prior ideas controlled which features appeared in cues, and participants immediately shifted their next ideas toward the shown cues. Together, these findings show how a frozen foundation-model evaluator can serve as a controllable feedback selector across evaluative criteria and open-ended tasks.
\end{abstract}

\section{Introduction}

Foundation language models encode rich conceptual structure inside their internal representations, but turning those representations into controllable mechanisms for human-facing AI systems remains an open challenge. Current interactive AI systems compress open-ended human work into opaque scalar scores or offer generative suggestions that steer subsequent thought and can narrow collective diversity \cite{ref5,ref36}. Neither approach exposes the model's internal representations so that specific concepts can be inspected or targeted directly. Meanwhile, representation analysis methods such as linear probes and sparse autoencoders have mainly been used to inspect or steer model internals offline, leaving open whether those same internal features can guide real-time interventions and measurably shape human behavior.

Creative ideation poses an especially demanding problem at this intersection. It underpins open-ended writing, design, and discovery, where no single right answer exists. Computationally, a system cannot simply maximize one score because each intervention must adapt to what a person has already explored. Supporting such ideation without taking over authorship therefore requires tracking which conceptual features a person has already expressed, such as an object's material, texture, or functional role. It also requires choosing which new feature to introduce next in an inspectable and controllable way.

Existing creativity support approaches leave idea evaluation disconnected from selecting cues that target specific conceptual features. Automated scorers predict originality \cite{ref24} and can raise performance when displayed \cite{ref4}, while leaving open which conceptual feature to suggest next. Prompted large language models (LLMs) can generate ideas, chain-of-thought rationales, or structured alternatives \cite{ref30,ref34}, while leaving the underlying scoring weights and delivered concepts unverified. Even history-adaptive and explanation-guided retrievers \cite{ref9,ref38,ref40} steer along aggregate score or distance axes, where equally distant examples can point in opposite conceptual directions. The central question we address is whether an evaluation model can use its interpretable internal representations to specify which conceptual features the next example should express.

We introduce SPARK (Sparse-autoencoder Probing for Actionable Representation Keys), a framework that turns a frozen foundation-model evaluator into an adaptive cue selector without fine-tuning. SPARK pairs a linear evaluation readout with a parallel frozen sparse autoencoder (SAE) \cite{ref3,ref19}, projecting readout weights onto each feature's decoder direction to assign every sparse feature an explicit evaluation coefficient. A reference coactivation graph then links features active in earlier ideas to inactive candidates, forming Actionable Representation Keys (ARKs) that guide retrieval of human-authored examples while keeping authorship with the user. For instance, in a standard divergent-thinking task such as the Alternative Uses Task \cite{ref10}, a participant who first suggests a \textit{doorstop} and a \textit{paperweight} for a brick has explored only weight. SPARK then targets inactive features with positive originality weights and retrieves a \textit{knife sharpener} for rough texture or \textit{brick dust as pigment} for color. Because this projection applies to any linear readout, designers can directly adjust evaluation sign, connection strength to prior ideas, or custom graph weights.

We evaluate SPARK across two open language-model families, three creative tasks, and three real-time human experiments. This work makes three contributions. First, we introduce SPARK, a framework that converts frozen foundation-model readouts and sparse features into inspectable, history-conditioned intervention keys without fine-tuning. The same mechanism adapts directly to various linear criteria \cite{ref32} and custom graph weights. Second, we show computationally that these feature-level controls verify target activation inside retrieved cues, generalize across model families, and transfer across creative tasks. Third, our human experiments separate the roles of real-time scores and directional cues and test how feature control before display shapes subsequent ideation and exploration experience. Together, these findings establish internal representations of foundation models as a substrate for designing and evaluating controllable feedback systems.

\section{Related Work}

\subsection{Creative ideation and its assessment}

Creative ideation can be evaluated along multiple dimensions. Originality captures the novelty of an idea, while creativity also depends on whether that idea is effective or appropriate \cite{ref32}. The Alternative Uses Task (AUT) elicits unusual uses for familiar objects \cite{ref10} and supports response-level ratings of originality \cite{ref1}. The Divergent Association Task (DAT) instead asks participants to generate unrelated words and measures the semantic distance among them \cite{ref23}. These tasks provide tractable measures of particular aspects of ideation without treating any single score as a complete measure of creativity.

Automated assessment has made these measures available during interaction. SemDis showed correspondence between semantic-distance measures and human creativity ratings across verbal tasks \cite{ref1}, while more recent approaches use language models to predict human ratings directly \cite{ref16,ref24}. Ocsai, for example, improved prediction of human AUT originality ratings by training language models on rated responses \cite{ref24}. Recent platforms and models extend automated AUT scoring across languages \cite{ref27,ref42}, and validation work examines model confidence and reliability in automated originality scoring \cite{ref25}. Such evaluations can also function as feedback. Providing automated originality feedback during AUT has been shown to increase the originality of generated responses \cite{ref4}. These findings establish evaluation as an actionable signal during ideation. A further design problem is deciding what concrete direction or material should accompany that signal to guide continued exploration.

\subsection{AI-supported ideation and the human creative experience}

AI support can shape the quality and trajectory of creative output. In short-story writing, access to AI-generated ideas increased judged creativity while also making stories more similar across participants \cite{ref5}. In visual ideation, participants using an AI image generator reproduced more features from an initial example than those without such inspiration support \cite{ref36}. These findings show that the material introduced during ideation can influence what people subsequently produce, making the choice of intervention itself an important part of creativity support.

The experience of ideation is also shaped by how assistance is provided. Greater influence over AI-assisted text has been associated with a stronger sense of ownership \cite{ref6}, while the Creativity Support Index distinguishes dimensions such as exploration, expressiveness, and immersion \cite{ref2}. Control in human-AI co-creativity has also been conceptualized as evolving across stages of interaction and depending on context \cite{ref15}. These perspectives motivate evaluating ideation support through both subsequent creative output and users' experience of exploration.

\subsection{History-aware and evaluative feedback selection}

Prior ideas provide one basis for selecting subsequent inspiration. Systems have adapted recommendations using categories already explored by a user \cite{ref9} or semantic relationships between earlier responses and candidate suggestions \cite{ref40}. In AUT, adaptive semantic cueing \cite{ref40} selects single-word prompts by varying semantic distance from the object and direction relative to earlier responses. These approaches make response history part of the selection policy and allow new material to be positioned relative to a person's ongoing ideation.

Other systems make exploration spaces or retrieval criteria more explicit, but still separate representation from evaluation. Domain-specific retrievers such as MUSE \cite{ref35} and RELEX \cite{ref22} rely on patent functional graphs or separate quality scorers paired with BM25 lexical matching, so retrieval operates outside the scoring model's internal feature coordinates. LLM-based systems such as Luminate \cite{ref34} and GraftMind \cite{ref17} prompt language models to organize alternatives or transform peer ideas, which also leaves generated guidance disconnected from the scoring model. What remains missing is a way to use a language model's own internal representations directly for both scoring and feature-level retrieval.

Evaluation-guided systems move closer to this goal by combining predicted quality or diversity with explanations, counterfactuals, and distance from prior ideas \cite{ref38}, while still steering along aggregate score and distance axes. SPARK instead links evaluation and selection through the evaluator's own internal features. It uses the sparse features of a scoring readout to pick inactive targets before retrieving a human-authored cue. This lets designers log targets in advance and check whether the delivered cue actually activates them.

\subsection{Interpretable representations as intervention targets}

Foundation models, including large language models (LLMs), derive much of their capability from rich internal representations, but these representations are difficult to use directly as units for intervention. Single activation dimensions can encode multiple semantically distinct features, such as an object's physical attributes, functional roles, or thematic contexts. At the same time, relevant information is often distributed across many activation dimensions. Superposition has been proposed as one explanation for this structure, with models representing more features than available dimensions by overlapping them in activation space \cite{ref7}.

Sparse autoencoders (SAEs) offer a way to separate these distributed representations into sparsely active feature directions. These features provide more interpretable units than individual activation dimensions or alternative decompositions in the settings studied \cite{ref3}. Moreover, open suites such as GemmaScope \cite{ref19} and Llama Scope \cite{ref12} make frozen sparse dictionaries available across open-weight model families. This makes SAE features useful as candidate units for interaction, because individual conceptual features can be identified, tracked, and targeted directly.

Recent work has begun to use SAE features for interactive editing, prompting, and retrieval. Amplio uses SAE-derived concepts as adjustable dimensions for human-in-the-loop text data augmentation \cite{ref43}. In prompting and retrieval, PULSE identifies SAE features tied to demonstration utility \cite{ref11}, and SAERec extracts sparse intent priors for item recommendation \cite{ref41}. SPARK takes a distinct route by projecting a linear readout trained on human originality ratings onto public SAE decoder directions \cite{ref12,ref19} and selecting targets inactive in a participant's prior responses. Because automated feature labels remain incomplete, SPARK treats SAE features as operational selection coordinates aligned with the scoring readout and evaluates their activation directly in delivered cues and human experiments.

\section{SPARK: System design and datasets}

\subsection{System overview}

A prompted language model can generate feedback from a user's ideas and history or evaluate ideas directly, but prompting exposes no readout weights that can be aligned with individual feature directions. The SPARK system first predicts an idea's evaluation score using a learned residual readout (Figure 1). In parallel, a sparse autoencoder (SAE) extracts feature activations from the same model representation. The system tracks these activations across submitted ideas and selects features that are inactive in earlier responses. In this study, target selection combines the requested readout direction with connection strength to features observed in earlier ideas. An Actionable Representation Key (ARK) is a selected SAE feature associated with an evaluation coefficient that specifies the intended direction of feedback. These keys link the selected feedback directions to human responses that activate the corresponding features. SPARK retrieves these responses as feedback cues, leaving users to construct and express their next ideas.

\begin{figure}[!tbp]
  \centering
  \includegraphics[width=0.96\linewidth]{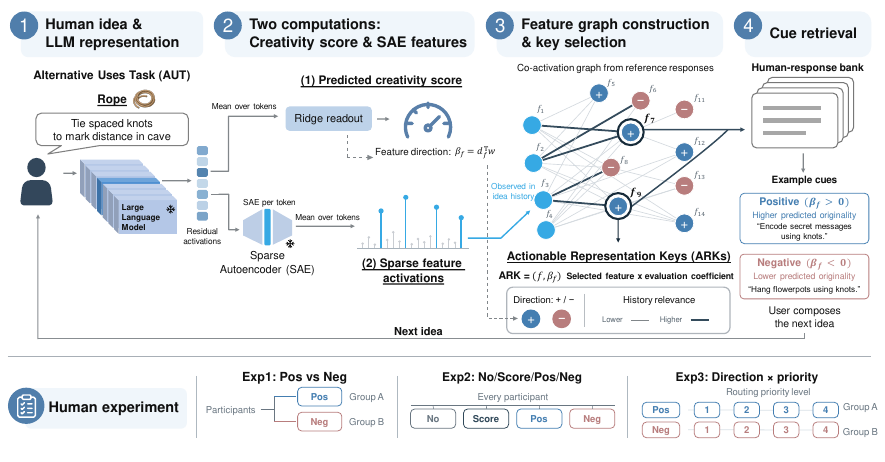}
  \caption{SPARK connects idea evaluation to adaptive cue selection. (1) A frozen language model encodes each response independently in its task context. (2) A linear readout scores the pooled response representation, while a frozen SAE extracts feature activations from the same response tokens. (3) SPARK accumulates active features across the response history. A reference coactivation graph links observed features to inactive candidates. Evaluation coefficients and history-connection priority then select target features, and each selected feature-coefficient pair forms an Actionable Representation Key (ARK). (4) Its feature ID retrieves an existing human response as an example cue, leaving the next idea to the user. The bottom row summarizes the human experiments.}
  \label{fig:1}
\end{figure}

In principle, this framework applies to any language-based ideation task where a linear evaluation direction can be learned from labeled responses, such as continuous ratings, binary judgments, or pairwise preferences. It only requires an existing cue bank of human responses to supply candidate cues, with no prior labels needed for new user responses. In this study, we instantiate this framework using originality scores in the Alternative Uses Task (AUT) on a single frozen language model and sparse autoencoder. We also examine task-specific adaptations to divergent word association and short-story writing using separate readouts and cue banks.

In our AUT implementation, the web interface provides two distinct outputs, response scores and directional cues (Figure 2). In score-feedback conditions, a readout score mapped to a 0 to 10 object-specific reference scale appears from the first valid response onward. In cue-feedback conditions, the system requests one example cue after the second valid response and keeps it visible for the rest of the trial. Later responses are recorded and scored with no further cue selected. Evaluation direction and routing priority are assigned as experimental conditions (Section 5).

\begin{figure}[!tbp]
  \centering
  \includegraphics[width=0.62\linewidth]{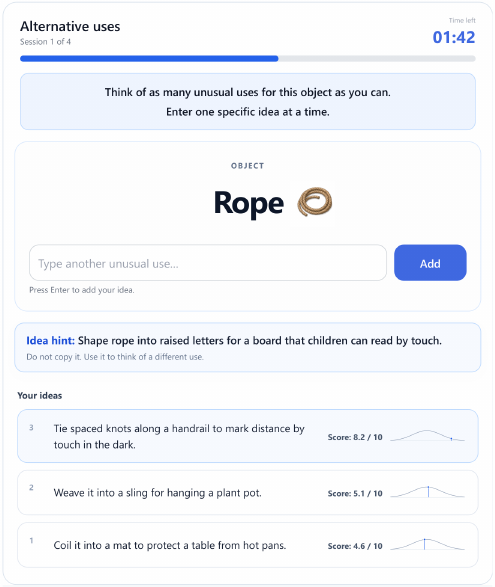}
  \caption{Illustrative AUT interface. The page presents the task object, response entry field, timer, submitted ideas, and condition-dependent feedback. Scores accompany valid responses in score-feedback conditions, and cue-feedback conditions request one directional cue after the second valid response. The interface was originally presented in Korean, and this English reconstruction uses example responses, scores, and cue content for illustration.}
  \label{fig:2}
\end{figure}

\subsection{Creativity scoring}

First, SPARK estimates a task-specific evaluation criterion, such as idea originality, from internal model representations. To train the linear readout, we encode each labeled response independently with its task context in a frozen foundation model and average the residual-stream activation across response tokens to obtain a response vector $h_t$. A Ridge readout \cite{ref13} learns to predict the evaluation target from this vector. For response $t$, the prediction is

\begin{equation}\label{eq:1}
  \hat{y}_t = \tilde{b} + w^\top h_t,
\end{equation}

where $w$ is the learned weight vector and $\tilde{b}$ is the intercept. After training, the readout is fixed and applied to new responses without prior labels. The same weights $w$ also determine the evaluation direction of SAE features, as described in the next section.

We also examine whether initial representations contain information about later or complete-output evaluations. Separate readouts predict the mean originality of subsequent AUT responses, or the overall score of a word list or story from its opening portion. These offline analyses examine the evaluation information available early in ideation (Sections 4.1 and 4.4).

\subsection{Actionable Representation Keys}

Whereas the readout summarizes each response as a single score, an SAE maps each response-token representation to a vector with only a small subset of active features. Its decoder combines feature activations along learned directions to approximately reconstruct the original representation. We apply a pre-trained frozen SAE to the residual-stream activations of response tokens and average each feature's activation across tokens, denoting the activation of feature $f$ in response $t$ by $a_{tf}$. The feature set $\mathcal{F}$, a fixed subset of SAE features used for tracking responses and selecting targets, is selected from reference activation distributions without using human ratings (Appendix A.1).

To relate each SAE feature to the evaluation score, we project the readout weights $w$ (rescaled from standardized Ridge weights as $w_j = \hat{\theta}_j / \sigma_j$) onto each decoder direction $d_f$ to obtain its evaluation coefficient $\beta_f$. Combining the linear SAE reconstruction with equation (1) decomposes the predicted score into feature contributions and a reconstruction residual,

\begin{equation}\label{eq:2}
  \hat{y}_t = C + \sum_{f} a_{tf}\beta_f + w^\top \varepsilon_t, \quad \beta_f = d_f^\top w,
\end{equation}

where $C = \tilde{b} + w^\top b_{\mathrm{dec}}$ is constant across responses and $\varepsilon_t$ is the averaged reconstruction error. The sign of $\beta_f$ indicates whether feature $f$ raises or lowers the readout prediction holding other terms fixed, and does not by itself imply a psychological construct or causal effect on human creativity.

We define an Actionable Representation Key (ARK) as the pair $(f, \beta_f)$ for a feature selected as a feedback target. Its coefficient specifies an evaluation direction, and its feature ID links that target to human responses that activate it. Here, ``key'' refers to the feature ID used to retrieve matching cues. To place activations on a common scale across task contexts, we rescale each feature by the ratio of its reference median positive activation $m_f$ to its context-specific median $m_{cf}$, setting $q_{tf} = (m_f / m_{cf}) a_{tf}$ and $\gamma_{cf} = (m_{cf} / m_f) \beta_f$. This preserves each feature's score contribution ($q_{tf}\gamma_{cf} = a_{tf}\beta_f$) while aligning activation units for history tracking and target selection.

\subsection{Selecting targets from the response history}

SPARK selects feedback targets within the requested evaluation direction using all ideas submitted so far. For each feature in $\mathcal{F}$, it retains the largest activation observed within the current task context as

\begin{equation}\label{eq:3}
  s_{tf} = \max_{1 \le r \le t} q_{rf},
\end{equation}

where $q_{rf}$ is the rescaled activation of feature $f$ in response $r$. This state preserves previously active features without increasing their values simply because the same activation recurs.

Unobserved features are candidates for the next cue. To relate them to features in earlier ideas, we use the weighted adjacency matrix $G^{(c)}$ of a graph built from reference responses in the same task context. Each node represents an SAE feature, and each edge reflects how often two features are active in the same response. We normalize coactivation counts by feature frequencies, downweight connections supported by few observations, and retain the strongest connections for each feature (Appendix A.1).

The graph is fixed, but the response history determines which features serve as starting points. For candidate feature $g$, we calculate its strongest activation-weighted connection to the history as

\begin{equation}\label{eq:4}
  B_{tg} = \max_{f \in \mathcal{F}} \left( s_{tf} G^{(c)}_{fg} \right).
\end{equation}

Here, $f$ indexes source features and $g$ indexes the candidate. Each product combines a source feature's accumulated activation with its graph edge weight to candidate $g$. Because unobserved source features have zero activation, they do not contribute to the maximum. Taking the maximum prevents many weak connections from outweighing a strong one. If no features have been observed, all connection values are zero. Thus, the same graph produces different candidate priorities for different response histories.

We next select candidates in the requested evaluation direction. For candidate feature $g$, the context-adjusted coefficient $\gamma_{cg}$ defined in Section 3.3 indicates its direction and weight in the readout. Positive candidates come from the upper half of positive coefficients, and negative candidates come from the lower half of negative coefficients. Candidates must also be inactive in prior responses ($s_{tg} = 0$) and connected to the current state ($B_{tg} > 0$). Finally, we require an available human response in the same context that activates the candidate feature and meets the requested evaluation direction.

Within the requested evaluation direction, SPARK can vary which candidates receive priority. By default, it selects $K$ features with the largest connection values $B_{tg}$. To vary routing priority, it divides candidates into groups by their connection rank and selects from a specified group. This allows targets to differ in their connection to earlier ideas while keeping the evaluation direction fixed. The selected targets form the ARKs for the current step. SPARK passes their feature IDs and selection order to cue retrieval.

\subsection{Retrieving cues that match the target features}

SPARK retrieves a human response that expresses the selected ARKs as a readable cue. The cue bank contains human responses with precomputed activations from the same model and SAE. Candidate cues must belong to the same task context and activate at least one target. To provide a related but nonrepetitive example, SPARK excludes exact matches and substantial lexical overlap, and restricts semantic similarity to the history to a predefined range (Appendix A.1).

Each candidate response activates multiple features with positive and negative evaluation coefficients. We assess their combined contribution across the feature set $\mathcal{F}$, including the selected targets. For candidate response $e$, this projection is

\begin{equation}\label{eq:5}
  P_c(e) = \sum_{f \in \mathcal{F}} q_{ef}\gamma_{cf},
\end{equation}

where $q_{ef}$ is the context-adjusted activation of feature $f$, and $\gamma_{cf}$ is its evaluation coefficient (Section 3.3). For the positive direction, we retain responses whose projection is at or above the context-specific reference median. For the negative direction, we retain those below it. This projection includes only the features in $\mathcal{F}$, so it differs from the full readout score in Section 3.2.

Among the remaining candidates, SPARK selects a response whose feature activations best match the target combination. Let $f_1, \dots, f_K$ denote the selected features in priority order. We collect their activations in a vector $v_e$ and assign larger weights to higher-priority targets via

\begin{equation}\label{eq:6}
  v_e = (q_{ef_1}, \dots, q_{ef_K})^\top, \quad \omega_k \propto \frac{1}{\log_2(k + 1)}.
\end{equation}

SPARK maximizes the cosine similarity $\cos(v_e, \omega)$ between the target activation vector $v_e$ and the rank-weight vector $\omega$, evaluating the relative balance of target activations over their total magnitude. Ties favor the candidate with more activated targets, then the larger summed weight of activated targets, and finally the earlier bank row. Recording the selected example and target feature IDs links the feature-level decision to the cue presented to the participant.

\subsection{AUT implementation and datasets}

We implemented SPARK as a web-based Alternative Uses Task (AUT) in which participants propose unusual uses for everyday objects, with each object defining a task context. Participants respond in Korean and receive scores and cues according to their assigned condition. Valid submissions are translated into English for scoring and feature extraction, while invalid submissions are retained in the records and excluded from scoring and state accumulation.

Scoring and feature extraction use frozen Gemma-2-9B \cite{ref8} at layer 21 together with a layer 21 16k GemmaScope SAE (\cite{ref19}, average L0 = 66, compared with a 131k SAE at average L0 = 58 in Section 4.3). From this 16k SAE, we fix a 512-feature set $\mathcal{F}$ from reference activation distributions without human ratings (Appendix A.1 and A.2). Each response is encoded independently with its task context in the template ``List unusual uses for a \{object\}. | \{response\}'', extracting activations only from response tokens. Token-level residual-stream vectors are averaged before applying the readout, whereas SAE activations are computed per token and then averaged, with response history accumulated in the feature state (Section 3.4).

We fitted the deployed readout on 6,391 English AUT responses from 738 participants across four objects (box, brick, knife, and rope) from the OSF Multilingual AUT Repository \cite{ref26}. Offline retrieval benchmarks evaluated 1,112 observed histories from 785 participants across three shared objects (box, brick, and rope) from the same repository \cite{ref26}. Experiments 2 and 3 tested four objects (box, brick, paperclip, and rope), and Appendix A.1 provides full implementation and dataset specifications. SPARK logged each cue's target features and selected examples at runtime, and all human-study analyses use those logged runtime records.

\FloatBarrier

\section{Computational Evaluation}

SPARK uses the internal representations of a frozen originality readout both to score ideas and to specify sparse features for cue selection. We first evaluate dense originality prediction and early prediction in AUT across models, task contexts, layers, and encoding modes (Section 4.1). We then test whether readout-aligned sparse targeting controls cue originality, target feature expression, routing priority, and content distinctiveness (Section 4.2), and compare sparse targeting against dense scoring, simpler retrieval rules, and alternative representations (Section 4.3). Finally, we test whether the same pipeline extends to word association and short-story writing when refitted to task-specific resources (Section 4.4).

\subsection{Creativity scoring and early prediction}

Frozen dense representations predicted human originality ratings for unseen participants beyond object identity and response length (Figure 3a). We evaluated 7,910 deduplicated English AUT responses from 888 participants across box, brick, knife, and rope in the OSF Multilingual AUT Repository \cite{ref26}. Within each training fold, we regressed human ratings on object and log(1 + word count) and fitted a Ridge readout on frozen Gemma-2-9B layer 21 response-token activations. In participant-separated five-fold cross-validation, test predictions correlated with adjusted human ratings at Pearson's r = .557 (R$^2$ = .311, p < .0001). The deployed four-object readout also generalized to five unseen objects (r = .552), and a 16-object readout reached r = .705 on the same unseen set. Originality prediction held across model families and peaked in middle transformer layers, with task context consistently improving accuracy (Figures 3b to 3d). Adding the task instruction and object name improved five-fold Spearman correlation in all four frozen models (Gemma-2-2B, Gemma-2-9B, Llama-3.1-8B, and Qwen-2.5-7B \cite{ref8,ref21,ref29}, all paired 95\% CIs above zero, Figures 3b and 3c). In Gemma-2-9B, prediction peaked at layer 18 (r = .559), remained similar at layer 21 (r = .557), and declined to .503 at the final layer and after final normalization (Figure 3d).

Scoring each response independently avoided prompt-order drift that emerged when prior ideas were prepended to the prompt. Across turns 1 to 8, prepending earlier responses increased the per-turn score slope by 0.100 raw readout units relative to independent encoding (95\% CI [0.095, 0.105]), supporting SPARK's choice to score responses alone and track history separately in the SAE feature state.

Initial idea representations also carried information about the originality of subsequent ideas at SPARK's two-response checkpoint (Figure 3e). A participant-separated Ridge readout on the mean sequential Gemma-2-9B layer 20 representation of the first two ideas predicted the mean originality of later ideas at Spearman's $\rho$ = .358 (p < .0001, Appendix A.2). This exceeded a response-length predictor ($\rho$ = .246) and fell below an offline benchmark using human ratings of the first two ideas ($\rho$ = .508).

\begin{figure}[!tbp]
  \centering
  \includegraphics[width=0.94\linewidth]{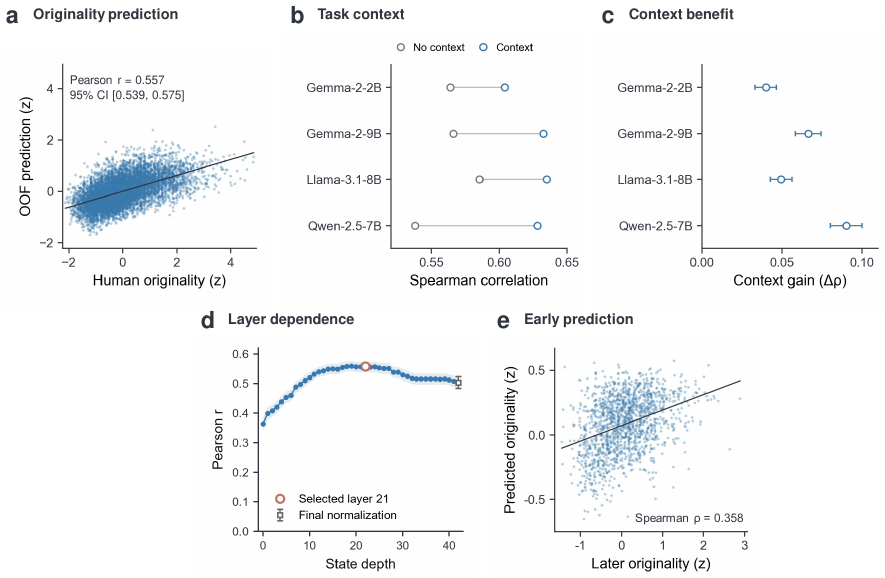}
  \caption{Creativity scoring and early prediction from model representations. (a) A Ridge readout predicts human originality ratings from frozen Gemma-2-9B layer 21 representations of AUT responses after accounting for object identity and response length. Each point is one of 7,910 held-out responses from 888 participants (OOF, out-of-fold prediction), and the line shows a linear fit. (b, c) Five-fold prediction with and without task context across four frozen language models (b) and the paired improvement from including context (c). (d) Originality prediction across Gemma-2-9B layers. The red circle marks SPARK's selected layer 21, and the gray square shows the representation after final normalization (depth 0 denotes the embedding). (e) Offline prediction of later originality from the first two ideas. Each point is one of 1,510 sessions from 868 participants on the standardized target scale, and the line shows a linear fit. Error bars indicate 95\% confidence intervals.}
  \label{fig:3}
\end{figure}

\subsection{Directional cue selection and target feature expression}

To test whether the originality readout from Section 4.1 can steer cue retrieval through sparse features, we projected its weights onto the 512-feature AUT set $\mathcal{F}$ selected without human ratings from the 16k SAE (Section 3.3). We then applied positive and negative directions to 3,112 histories (1,112 observed participant histories and 2,000 constructed pairs) using the reference graphs and screened four-object AUT cue bank built from the Ocsai corpus \cite{ref24} (Appendix A.1). Positive-direction cues averaged 2.46 versus 1.93 for negative-direction cues on a five-point human rating scale (paired difference = 0.53, 95\% CI [0.50, 0.57], p < .0001, Figure 4a, Appendix A.2). Excluding candidate cues that overlapped with the readout training set left this separation intact on the observed histories (positive mean 2.512, positive minus negative = +0.497).

Requesting more target features reduced how often all targets were expressed together, while increasing cue diversity up to three targets (Figures 4b and 4c). Varying the target count from one to five returned a cue for every history, with mean target expression (the fraction of requested target features active in a cue) declining from 99.8\% at two targets to 82.1\% (positive) and 85.4\% (negative) at five targets (Figure 4b). Cue diversity, measured by effective cue count ($N_{\mathrm{eff}} = \exp(-\sum_j p_j \log p_j)$, where $p_j$ is the fraction of histories selecting cue $j$), rose sharply from 45 to 59 with one target to 615 to 809 with two targets and peaked at 665 to 933 with three targets (Figure 4c). With one target, all eligible cues tie at cosine similarity 1 and fall back to bank order, whereas requesting more than three targets lowered target expression without further gains in diversity. We therefore use three targets in the remaining analyses and human experiments.

Routing priority reliably shifted graph connectivity and target expression (Figures 4d and 4e). Selecting three targets from four graph-connection rank groups (priority 1 weakest to priority 4 strongest) followed the intended connection ordering (Figure 4d). Lowering priority from 4 to 1 reduced target expression from 96.7\% to 81.9\% in the positive direction and from 97.5\% to 76.3\% in the negative direction (Figure 4e). All settings returned a cue for every history, with lower priorities expressing fewer of the three targets together.

Targeted cues also carried distinctive semantic content beyond predicted originality and distance from earlier ideas. We compared SPARK's positive cues against candidates matched on predicted score and history distance, which had similar human ratings (+0.026 points, 95\% CI [\mbox{-0}.036, 0.087]). External sentence embeddings identified the intended target combination among four candidates more accurately by 19.9 percentage points on GTE \cite{ref18} (95\% CI [14.1, 25.6]) and 16.7 on MPNet \cite{ref33} (95\% CI [11.4, 22.0]). Smaller gains persisted when evaluation split the bank into halves with no shared wording.

\begin{figure}[!tbp]
  \centering
  \includegraphics[width=0.88\linewidth]{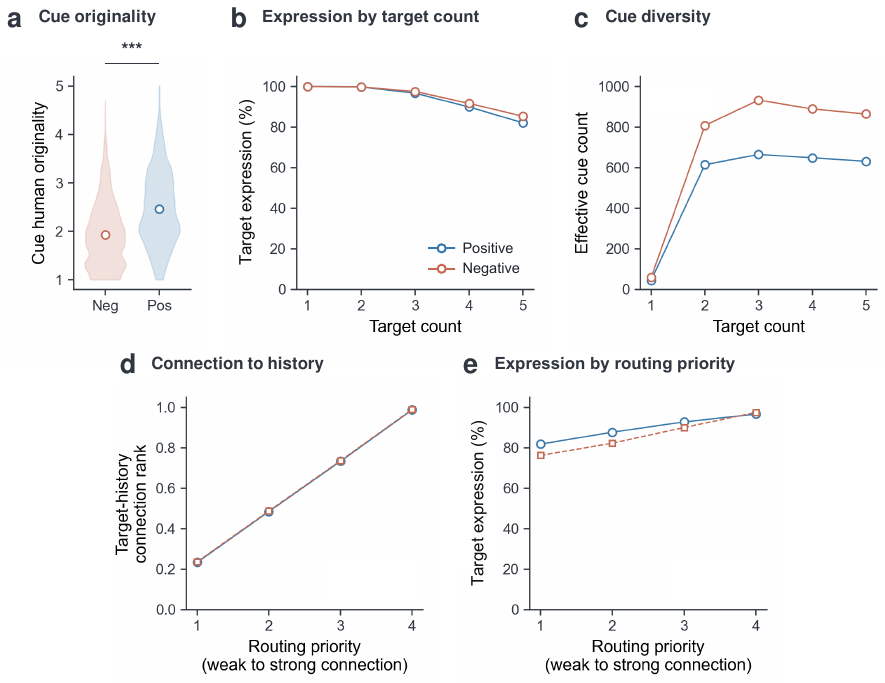}
  \caption{Directional cue selection, target expression, and routing priority. Both directions were applied to the same 3,112 histories using the fixed AUT resources and readout. (a) Human originality ratings of cues selected with three targets (violins show selection distributions, open circles show means, and cues can recur across histories). (b) Mean fraction of selected targets activated in a cue as target count varies from one to five. (c) Effective number of cues selected across histories for the same target counts. (d, e) With three targets, routing priority selects groups from the weakest (1) to the strongest (4) graph connections to the history, showing the mean normalized connection rank within each eligible set (d) and the mean percentage of the three targets activated in the retrieved cue (e). Blue lines denote positive selection and red lines denote negative selection, and panels b to e show descriptive means (***p < .001, two-sided).}
  \label{fig:4}
\end{figure}

\subsection{Sparse features versus simpler rules and alternative representations}

Keeping dense scoring separate from sparse targeting reflects a trade-off between preserving score accuracy and isolating selective features. Across adjacent response pairs, score changes left unexplained by SAE reconstruction still correlated with human rating changes at r = .343 for the 16k SAE and r = .352 for a 131k SAE, similar to PCA residuals (.381 and .403). Because sparse reconstruction discards rating-relevant signals, SPARK scores from the full dense residual stream. Conversely, individual SAE features were more selective and interpretable than PCA directions on held-out objects. Removing an SAE feature shifted readout scores more specifically for active than for inactive responses at matched activation rates (mean AUC = .874 versus .838). SAE bases also showed 45\% to 60\% less sign cancellation across feature contributions, and automated descriptions predicted held-out activation more accurately for the 16k SAE than for PCA-512 (AUROC = .617 versus .561).

Individual SAE features also captured distinct patterns of conventional versus novel ideation. Qualitatively, top negative SAE-512 features on held-out objects aligned with routine functional uses, such as holding papers for a paperclip (f13902, held-out AUROC = .747) or organizing wires (f14036, AUROC = .880). By contrast, top positive features aligned with transformative or figurative uses, such as chain mail for a paperclip (f9295, AUROC = .764) or the Statue of Liberty for a spoon (f6704, AUROC = .793, Appendix A.2). Across responses, negative-weighted feature contributions correlated negatively with 20-nearest-neighbor embedding density even after controlling for object, word count, and dense score (r = \mbox{-.2}05 to \mbox{-.2}77 across E5, GTE, and MPNet, with 66\% to 70\% of the top 50 negative features adding predictive power). This pattern indicates that negative features track crowded regions of typical responses beyond what the dense score captures alone.

To test what feature-level targeting adds beyond simpler heuristics, we compared SPARK across the 1,112 observed histories against a rule that selects the candidate farthest from the participant's first two ideas among the top 10\% by predicted originality. As expected, this rule yielded higher mean human originality ratings than SPARK (3.187 versus 2.512). We also used external sentence embeddings to test whether each cue lay closer to examples of the intended three-feature target than to three other candidate feature sets for the same history (25\% chance level). On this test, the simpler rule performed at chance (24.7\% with GTE and 25.4\% with MPNet), whereas SPARK cues matched the intended target in 44.2\% of histories with GTE and 37.4\% with MPNet (+19.4 and +12.0 percentage points). Similar gains held against rules combining predicted originality with either similarity or distance to the earlier ideas. Heuristics based on predicted scores and semantic distance therefore maximize raw cue ratings, whereas aligning readout weights with SAE features enables targeted retrieval of specific concepts from the scoring model.

To test whether this pipeline depends on one model family or sparse dictionary, we rebuilt the AUT system with frozen Llama-3.1-8B at its middle layer (layer 15 of 32) and the Llama Scope 32k residual SAE \cite{ref12} while keeping the data, splits, feature selection rules, cue bank, and 1,112 observed histories unchanged (Figure A1, Appendix A.2). Under identical readout and evaluation code, the Llama dense readout matched Gemma-2-9B on ordered session-context scoring across the 7,910 responses (r = .552, 95\% CI [.534, .570] versus .554 for Gemma-2-9B, compared with .557 for independent encoding in Section 4.1), with modestly lower accuracy on standalone responses (.617 versus .644) and unseen objects (.495 versus .552). Rebuilding the 512-feature set without ratings, along with the coactivation graph and directional projection on Llama Scope, reproduced the main cue selection effects. After excluding candidates from readout training, positive cues exceeded negative cues in human originality ratings by +0.439 points (95\% CI [0.382, 0.495], versus +0.497 for Gemma-2-9B). Positive target expression also increased monotonically from priority 1 to priority 4 (79.0\% to 98.4\% of targets, with cues activating all three targets rising from 39.7\% to 95.5\%). On the four-candidate target-matching test, Llama SPARK again outperformed the top-10\% farthest rule by 18.5 percentage points with GTE (95\% CI [14.7, 22.3]) and 17.7 percentage points with MPNet (95\% CI [14.1, 21.5]), comparable to Gemma-2-9B under the same code (+17.9 and +11.4 percentage points). Mean human ratings showed the same trade-off against that simpler rule (2.454 versus 3.350).

\subsection{Scoring and cue selection across creative tasks}

The same pipeline extended beyond AUT to word association (DAT) and short-story writing while keeping Gemma-2-9B layer 21 and its SAE frozen (Figure 5). Task-specific Ridge readouts were fitted to the averaged representations of the first three words of a DAT list or the first two sentences of a story in output-separated five-fold cross-validation. Predictions correlated with full-list DAT scores at r = .628 across 8,998 lists \cite{ref23}, with human creativity ratings at r = .316 across 453 human- and model-written stories \cite{ref14}, and with human-rated novelty at r = .298 across 291 stories from Doshi and Hauser \cite{ref5} (Figures 5a-c, Appendix A.2). Because each target scores the complete output including its observed opening, these results measure early representational information about overall output quality.

Directional cue selection also shifted cue quality in both tasks. Each task used its own fitted readout, 512-feature set selected without ratings, coactivation graph, and cue bank of human responses, with query sources excluded from fitting and retrieval. Requesting three targets per direction retrieved complete same-prompt human stories for story writing and unseen additional words for DAT. Across 224 story histories, positive-direction cues had higher human creativity ratings than negative-direction cues (paired difference = 0.65, 95\% CI [0.55, 0.75], Figure 5d). Across 8,148 DAT histories, positive-direction words had greater mean GloVe \cite{ref28} cosine distance from the three observed words (difference = 11.98 on a 0 to 100 distance scale, 95\% CI [11.71, 12.25], Figure 5e). We next examine how presenting SPARK scores and cues affects human ideation in AUT.

\begin{figure}[!tbp]
  \centering
  \includegraphics[width=0.94\linewidth]{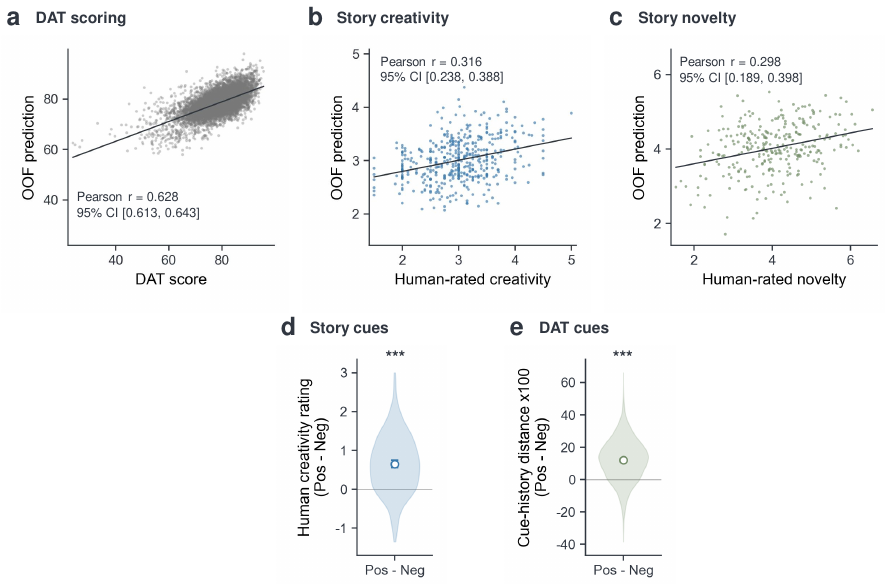}
  \caption{Scoring and directional cue selection beyond AUT. (a-c) Task-specific Ridge readouts use frozen Gemma-2-9B layer 21 representations and output-separated five-fold cross-validation on the first three words of 8,998 DAT lists (a) or the first two sentences of 453 creative stories (b) and 291 stories from Doshi and Hauser (c). Targets evaluate the complete output including its observed opening, lines show linear fits, and two-sided Pearson p values are below .0001 in a to c. (d, e) Separate task-specific readouts, 512-feature sets, graphs, and human-response cue banks support paired positive and negative selection with query outputs excluded from fitting and retrieval. Cues are complete human-written stories with the same prompt evaluated by human creativity ratings across 224 story histories (d), or additional words evaluated by mean GloVe cosine distance from the three history words multiplied by 100 across 8,148 DAT histories (e). Violins show within-history positive minus negative differences, open circles show mean paired differences with 95\% query-source bootstrap confidence intervals, and both contrasts satisfy ***p < .001.}
  \label{fig:5}
\end{figure}

\FloatBarrier

\section{Human Evaluation}

\subsection{Study design and measures}

We conducted three experiments to examine how SPARK's feedback affects idea originality, subjective experience, and feature adoption during the AUT (Appendix A.3). Experiment 1 compared positive and negative cues between participants in a single-trial AUT task (n = 18, individual ages not recorded). Experiment 2 tested what directional cues add beyond real-time scoring by comparing No Feedback, Score Only, Score+Positive, and Score+Negative within participants across four objects (n = 46, mean age 25.67 years, SD 8.40). Because automated originality score feedback can substantially raise AUT originality on its own \cite{ref4} and SPARK computes scores and selects cues from the same representation, Score Only provides the baseline needed to separate cue effects from score display alone. Experiment 3 assigned cue direction between participants and varied four routing priorities within participants across the same four objects, from priority 1 (weakest) to priority 4 (strongest). Real-time scores appeared in every trial (n = 47, mean age 23.43 years, SD 5.62).

Each trial allowed 120 seconds for participants to enter unusual uses in Korean, with condition and object order following Williams-based schedules \cite{ref39} in Experiments 2 and 3. Submitted Korean responses were checked for validity and translated into English for frozen layer 21 scoring and feature extraction, with invalid entries excluded from scoring and history state (Appendix A.1). Conditions with score feedback displayed a 0 to 10 originality score from the first valid response onward, and conditions with cues requested one prepared Korean example after the second valid response and kept it visible for the remainder of the trial. After each trial in Experiments 2 and 3, participants rated four 7-point statements on exploring diverse directions (Q1), feeling confined to similar directions (Q2), perceived originality (Q3), and perceived capacity to keep generating ideas (Q4). All participants gave informed consent under approval from the Institutional Review Board of Seoul National University (IRB No. 2509/003-035) and the Institutional Review Board of Seoul National University Hospital (IRB No. E-2606-045-1750).

Primary originality analyses evaluated valid responses from the third onward alongside score trajectories across the trial. To avoid circular evaluation on SPARK's own readout, we also scored responses with two external originality measures. First, we applied OCSAI2 \cite{ref24} directly to raw Korean responses (and English translations in Experiment 1). Second, we computed a nearest-neighbor human-rating estimate by taking the similarity-weighted average of existing human originality ratings for the five closest same-object responses in frozen MiniLM embedding space \cite{ref31}, using no SPARK weights or predictions.

\subsection{Experiment 1: Directional cue effects on originality trajectories}

In Experiment 1, positive SPARK cues led to larger increases in originality scores than negative cues during a single AUT trial (n = 10 positive versus n = 8 negative, Figure 6). Mean score change from the first two responses to later responses was +2.08 points under positive cues and \mbox{-0}.45 under negative cues, a between-group difference of 2.53 points (95\% CI [0.36, 4.70], p = .025, Figure 6a). Positive cues also produced a steeper linear score trajectory across all valid responses, with a slope difference of 1.32 points per response (95\% CI [0.28, 2.36], p = .016, Figure 6b). Adjusting for initial scores and task object gave similar estimates (mean-change difference 2.46, 95\% CI [\mbox{-0}.12, 5.04], p = .060, and slope difference 1.25, 95\% CI [0.13, 2.38], p = .032).

\begin{figure}[!tbp]
  \centering
  \includegraphics[width=0.52\linewidth]{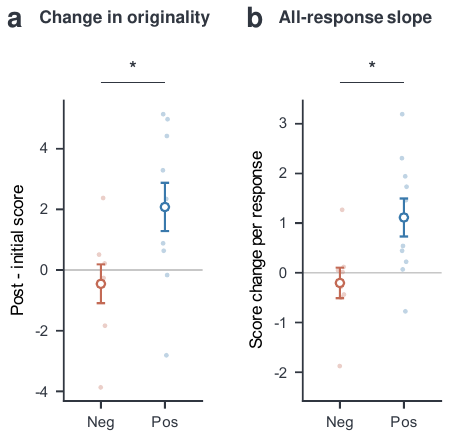}
  \caption{Experiment 1 score changes under positive and negative feedback. (a) Change from the mean of the first two valid responses to the mean of subsequent responses. (b) Linear score slope across all valid responses. Both panels show the same 18 participants (positive n = 10, negative n = 8). Small points represent participants, and open circles and error bars show group means ± SEM. Positive versus negative comparisons used two-sided Welch's t-tests (a, p = .025, and b, p = .016, *p < .05).}
  \label{fig:6}
\end{figure}

External originality measures showed consistent directional trends, though confidence intervals were wide in this small sample. Rescoring the stored English responses with OCSAI2 \cite{ref24} favored positive over negative cues for both mean-score change (+0.355, 95\% CI [\mbox{-0}.060, 0.770], p = .088) and all-response slope (+0.203 per response, 95\% CI [\mbox{-0}.012, 0.418], p = .061). The nearest-neighbor human-rating estimate likewise gave higher scores from the third response onward under positive cues (+0.410, 95\% CI [0.030, 0.790], p = .036, two-sided Welch's t-test, Appendix A.3). Because Experiment 1 compared positive and negative cues in a single between-participant trial, Experiment 2 next tested what directional cues add beyond showing real-time scores alone within participants.

\subsection{Experiment 2: Directional cue effects beyond score feedback}

Experiment 2 tested what directional cues add beyond real-time score feedback by comparing No Feedback, Score Only, Score+Positive, and Score+Negative within each participant across four objects (Figure 7, Appendix A.3). Displaying real-time scores alone raised originality score from the third response onward from 4.53 under No Feedback to 5.33 under Score Only (paired difference = +0.80, 95\% CI [0.21, 1.38], p = .009; with Korean OCSAI2 = +0.282, 95\% CI [0.100, 0.472]). Trials combining directional cues with scores did not further increase mean originality beyond Score Only (Score+Positive versus Score Only = \mbox{-0}.54, p = .117, Score+Negative = \mbox{-0}.18, p = .533). Thus, although score-plus-cue trials tended to exceed No Feedback, any gain in average originality could not be separated from the effect of displaying scores alone.

By contrast, adding SPARK cues to scores improved participants' subjective experience of exploration. Relative to Score Only, cues reduced how confined participants felt to similar directions (reverse-scored Q2 difference = +0.435 on the 7-point scale, 95\% CI [0.043, 0.848]), and Score+Positive increased perceived capacity to keep generating ideas (Q4 difference = +0.39, 95\% CI [0.05, 0.73]). However, this subjective shift did not appear in the semantic diversity of the ideas themselves. Relative to Score Only, pairwise MiniLM cosine distance \cite{ref31} showed no reliable change either among a participant's own later responses (+0.002, 95\% CI [\mbox{-0}.056, 0.057]) or across different participants' responses (\mbox{-0}.008, 95\% CI [\mbox{-0}.041, 0.024]).

\begin{figure}[!tbp]
  \centering
  \includegraphics[width=0.96\linewidth]{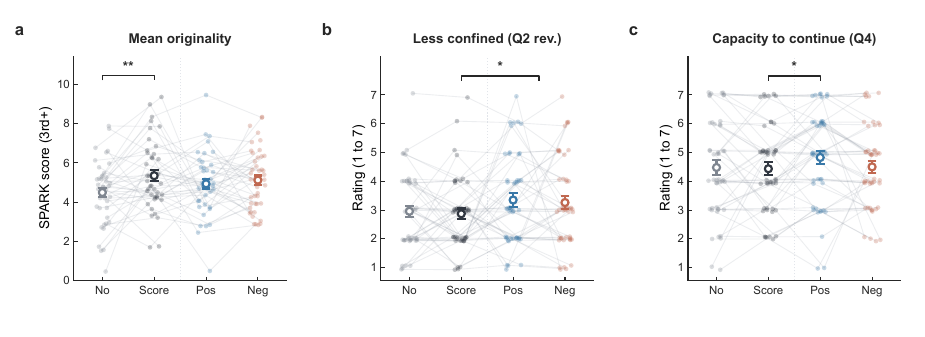}
  \caption{Experiment 2 originality scores and reported ideation experience. (a) Mean SPARK originality from the third valid response onward across No Feedback (No), Score Only (Score), Score+Positive (Pos), and Score+Negative (Neg). Score Only raised originality relative to No Feedback (p = .0086). (b) Perceived freedom from feeling confined to similar directions (reverse-scored Q2). Adding cues (pooled Pos and Neg) reduced confinement relative to Score Only (p = .0409). (c) Perceived capacity to keep generating ideas (Q4). Score+Positive increased perceived capacity relative to Score Only (p = .0250). Open circles and error bars show means and SEM, small points with faint lines connect individual participants across adjacent conditions, and brackets mark two-sided paired t-tests on complete pairs (*p < .05, **p < .01).}
  \label{fig:7}
\end{figure}

\subsection{Experiment 3: History-connection priority effect during ideation}

Experiment 3 tested how varying the graph connection strength between target features and a participant's prior ideas shapes real-time cue delivery and immediate ideation. Forty-seven participants were assigned to positive (n = 22) or negative (n = 25) cues and completed four AUT trials spanning routing priorities 1 (weakest connection) through 4 (strongest connection), with real-time scores displayed throughout. Inside the 180 delivered Korean cues, routing priority controlled target expression directly, raising the mean share of active targets from 71.1\% at priority 1 to 94.8\% at priority 4 and nearly tripling the share of cues activating all three targets simultaneously from 28.9\% to 84.4\% (Figure 8a).

Participants immediately shifted their ideas toward the cue they saw (Figure 8b). Relative to matched control cues from other participants for the same object and direction, participants' first response after display moved clearly closer to the shown cue across all three embedding models (MPNet = +0.062, 95\% CI [0.034, 0.090]; MiniLM = +0.055, 95\% CI [0.024, 0.087]; E5 = +0.013, 95\% CI [0.007, 0.019]). Control cues were matched on similarity to the opening two ideas. This shift persisted on the second response after display (MPNet = +0.051) and decayed by the third onward (+0.016, first minus later = +0.037, [0.008, 0.067]), occurring in both cue directions and holding across all outlier rejection and robustness checks. This movement reflected partial adaptation instead of verbatim copying, as only 1 of 766 responses after display matched the shown cue exactly and mean cosine similarity to the cue remained modest (MPNet = 0.289, MiniLM = 0.240).

Across priorities, directional responses also diverged at stronger history connections. Under positive cues, immediate movement toward the cue rose from priority 1 to priority 4 (MPNet = +0.036 to +0.073), whereas under negative cues it dropped at priority 4 (+0.012). At priority 4, this yielded an adjusted positive minus negative gap of +0.026 (95\% CI [0.001, 0.051]) on E5 and +0.073 on MPNet. Adjusted originality on that first response after display was also higher under positive cues, especially at priorities 3 and 4 (overall +0.714 on SPARK and +0.238 on Korean OCSAI2). Together, these findings indicate that delivered cues shape ideation most directly on the next one to two responses, where strongly connected positive examples appear easier for participants to build on than strongly connected negative ones.

At the feature level, target features appeared more often in later responses as routing priority rose from 1 to 4 (0.305 to 0.647 per response, Figure 8c, Appendix A.3). However, evaluating those same target features on same-object Experiment 2 trials without cues showed the same rise (0.280 to 0.700, matched difference = \mbox{-0}.004, 95\% CI [\mbox{-0}.090, 0.082]). Because stronger graph connections favor familiar features that people already generate on their own, testing whether cues induce feature-level adoption beyond general cue similarity will require randomized trials where logged cues are sometimes withheld (Section 6).

\begin{figure}[!tbp]
  \centering
  \includegraphics[width=0.98\linewidth]{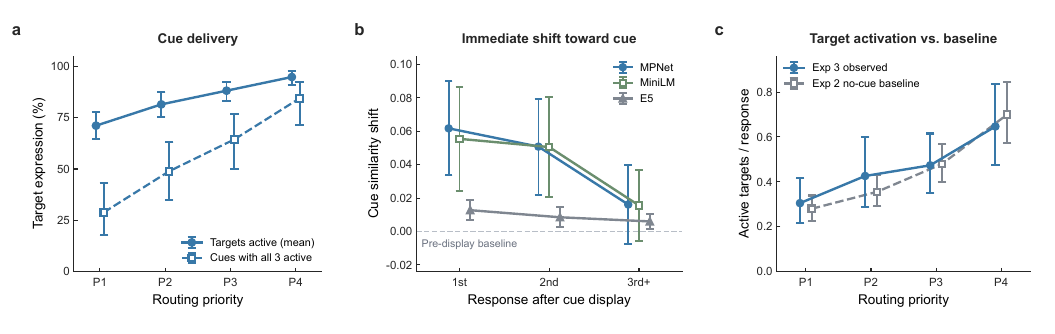}
  \caption{Experiment 3 cue delivery and subsequent ideation across routing priorities. (a) Mean share of the three requested targets active per cue and percentage of cues activating all three targets simultaneously across routing priorities P1 to P4. (b) Semantic similarity shifts toward the shown cue relative to matched control cues on the first, second, and third or later responses after display across MPNet, MiniLM, and E5 (dashed line marks the pre-display baseline). (c) Mean active target features per response from the third valid response onward in Experiment 3 alongside natural emergence in no-cue Experiment 2 trials. Error bars show 95\% confidence intervals.}
  \label{fig:8}
\end{figure}

\FloatBarrier

\section{Discussion}

Internal representations of frozen foundation models can serve both as evaluators and as controllable units for adaptive intervention when linear readout weights are projected onto sparse features. Here, we implemented this principle in SPARK for creative ideation, reusing a single frozen representation to score ongoing responses and retrieve history-conditioned human examples across three creative tasks and three human experiments. Together, these computational and human studies show that this unified design predicts idea quality early, embeds requested sparse features reliably at higher routing priorities, and separates the complementary roles of real-time scores and directional examples during ideation.

Aligning linear readout weights with sparse autoencoder features adds inspectable, directional control that black-box retrieval and direct prompting do not expose. Direct prompting of a generative language model can produce examples or structured alternatives from a history, even when paired with verbalized rationales or chain-of-thought explanations \cite{ref30,ref34}. However, prompting neither exposes the evaluation weights behind a choice nor lets a designer verify which internal features an example expresses before feedback delivery.

History-adaptive and explanation-guided retrieval rules based on predicted quality and semantic distance \cite{ref9,ref38,ref40} also operate along overall score and distance axes without tying selection to the evaluator's own feature coordinates. Selecting the farthest candidate among the top 10\% by predicted originality yielded higher human ratings than SPARK. However, those cues matched SPARK's intended target features only at the chance level in external embedding spaces, whereas SPARK cues reached 44.2\% (GTE) and 37.4\% (MPNet). Keeping dense scoring separate from sparse targeting also addressed the reconstruction trade-off, because score changes unexplained by SAE reconstruction still tracked human rating changes while individual SAE features \cite{ref3,ref19} provided more selective and interpretable coordinates than PCA directions.

Because readout weights project onto SAE decoder directions for any linear objective, this architecture applies beyond originality. Designers or researchers can swap or combine readouts for criteria such as originality and appropriateness \cite{ref32}, feasibility, or stylistic goals while keeping the underlying language model and SAE frozen. The feature coactivation graph also supports operations beyond evaluation sign and connection priority, complementing state-tracking ideation interfaces \cite{ref17}. Designers can weight or label feature communities across the graph to steer which directions enter retrieval, analogous to coloring nodes by desired conceptual domains or material properties. This extends earlier uses of sparse autoencoder concepts for text augmentation \cite{ref43} to feature-level control during ongoing human ideation. Although specialized pipelines may optimize any single scoring or retrieval metric further, reusing the representations of widely deployed language models provides a direct way to add controllable feedback without fine-tuning the backbone.

The human experiments point to complementary cognitive mechanisms behind real-time scores and adaptive cues. Real-time score feedback may provide an immediate evaluative target that encourages people to push for higher originality, raising mean originality strongly on its own in Experiment 2. Directional cues did not raise average originality beyond score display, but they gave participants reachable examples anchored to what they had already explored. Because participants remain free to adapt or branch from those examples while authoring every idea themselves \cite{ref6,ref15}, cues helped participants feel less confined and better able to keep generating ideas. Adapting cues to each individual's distinct opening ideas could also be tested against the collective homogenization observed when generative AI supplies similar ideas to everyone \cite{ref5}.

Experiment 3 clarifies both the timing of cue influence and a core design trade-off in graph-based routing. Delivered cues shaped ideation most directly on the first one to two responses after display through partial adaptation instead of verbatim copying \cite{ref36}, and strongly connected positive examples may be easier to build on than negative ones. At the same time, raising graph-connection priority improved target expression inside a cue bank because stronger connections favored familiar features people already generate on their own. For adaptive creativity support, these observations indicate that focusing interventions on the immediate window after display and decoupling faithful target expression from baseline familiarity are key to steering exploration toward less expected directions (Appendix A.3).

Addressing these design goals directly motivates the next stage of work, alongside several scope boundaries of the current studies. Our human experiments used two-minute AUT trials with a single delivered cue, differed in object sets from the English training and replay corpora, and did not include a cue-only arm without real-time score display. Future experiments can test feature-level uptake causally by randomly displaying or withholding logged cues within the immediate window of one to two responses, and by adding a cue-only condition to isolate example effects without score anchoring. Pairing ARK targets with larger cue banks or SAE-verified cue generation can also hold target expression constant while independently varying familiarity and semantic distance. Testing this framework with human participants in word association, short-story writing \cite{ref5,ref14,ref23}, multi-turn drafting, and multimodal domains remains a promising direction for adaptive creative support.

\FloatBarrier

\section{Conclusion}

SPARK shows how the internal representations of a foundation language model can be used both to score ongoing ideas and to specify controllable, history-adapted example cues. Across computational benchmarks spanning two model families and three creative tasks alongside three human experiments, aligning readout weights with sparse autoencoder features delivers requested concepts, shapes participants' immediate next ideas through partial adaptation, and clarifies the complementary roles of real-time scores and directional cues. Together, these findings show that projecting linear evaluation probes onto sparse features provides a general framework for turning frozen language models into controllable feedback systems across evaluative criteria and interactive domains, including writing, design, and adaptive learning.

\FloatBarrier
\section*{Acknowledgments}

We thank Dajung Kim for their help with data collection and experimental support. OpenAI Codex, Claude Code, and Gemini Antigravity assisted with code generation, revision, and debugging for the research pipeline and the SPARK web interface. This work was supported by the Basic Science Research Program through the National Research Foundation of Korea (NRF) funded by the Ministry of Education (RS-2024-00462460), an NRF grant funded by the Korean government (MSIT) (RS-2023-00265406), the Global-LAMP Program of the NRF grant funded by the Ministry of Education, and the Creative-Pioneering Researchers Program at Seoul National University.

\clearpage
\appendix
\renewcommand{\thesection}{A}
\renewcommand{\thesubsection}{A.\arabic{subsection}}
\renewcommand{\thefigure}{A\arabic{figure}}
\setcounter{figure}{0}
\section*{Appendices}

\subsection{Implementation, datasets, and prompts}

\textbf{Models, layer indexing, and token pooling.} The primary AUT system uses frozen Gemma-2-9B at layer 21 and the frozen 16k GemmaScope residual SAE (average L0 = 66). Each response is encoded independently with the template prompt ``\textit{List unusual uses for a \{object\}. | \{response\}}'', averaging residual activations over response tokens after the prefix. Tokenwise JumpReLU SAE activations are computed with the frozen checkpoint encoder and averaged over response tokens before restricting to the 512-feature set. Ridge readouts (with regularization set to the training sample size) are converted back to residual-stream units for scoring and decoder projection.

\textbf{Feature selection, reference scales, and display calibration.} The English AUT reference corpus contains 19,668 responses across 21 objects from the OSF Multilingual AUT Repository \cite{ref26}. The 512-feature set is selected without human ratings from 16,369 responses across 16 objects (holding out bottle, pants, paperclip, shovel, and spoon) by restricting to features active in at least 30 and at most 25\% of rows and ranking by total median-normalized activation multiplied by inverse document frequency. Object-specific positive medians from the full reference corpus scale user and bank activations via the rescaling transform in Section 3.3. For the Korean human studies, raw readout predictions are mapped to a 0 to 10 display scale via $\mathrm{clip}(5 + 2.5z, 0, 10)$ using object means and standard deviations from the reference corpus.

\textbf{Coactivation graph, priority routing, and cue-bank filters.} Each object coactivation graph is built from binarized positive activations in the reference corpus using support-adjusted coactivation cosine (binary cosine multiplied by $n_{fg} / (n_{fg} + 10)$), keeping the symmetric union of each feature's 20 strongest positive neighbors. Priority levels 1 to 4 partition eligible candidates into four quartiles by ascending history connection, selecting the three highest-connection targets within the chosen quartile. For the screened four-object AUT cue bank (box, brick, paperclip, and rope, drawn from the Ocsai corpus \cite{ref24}), three language models (GPT-5.4-mini, Claude Haiku 4.5, and Gemini 3.7 Flash) screened public English AUT responses for clear, plausible object use (at least 2 of 3 agreement) and display safety (unanimous agreement). After a Korean translation review (below), the bank retained 8,060 final cues (4,593 excluding texts used to train the readout). Retrieval excludes exact history matches, requires maximum frozen E5 \cite{ref37} cosine similarity to prior ideas between 0.15 and 0.80 and content-word overlap below 50\%, and selects the best-matching candidate without relaxing these filters.

\textbf{Korean preprocessing, translation review, and runtime logging.} During human trials, GPT-5.4-mini validated each Korean submission permissively as any plausible object use (rejecting only clear non-responses) and produced a concise literal English translation without elaboration. Cue translations were generated by Gemini 3.7 Flash and audited by GPT-5.4 for meaning fidelity and safety (verbatim prompts appear below). Runtime logs recorded object, condition, priority, display and submission timestamps, target feature IDs, and selected cues, with all 180 delivered cues in Experiment 3 mapped back to their English bank entries.

\begin{promptbox}{Validation and translation prompt (verbatim)}
\noindent You preprocess exactly one Korean participant response from an Alternative Uses Task (AUT). The task object is context.\\
\noindent Decide only whether the response can reasonably be interpreted as an intended or actual use of that object. Reject only a clear non-response. Be deliberately permissive: if the response is ambiguous, underspecified, elliptical, question-shaped, unusual, or permits multiple interpretations but at least one reasonable interpretation is an object use, return valid. When uncertain, return valid.\\
\noindent Do not judge creativity, originality, usefulness, feasibility, safety, appropriateness, grammar, or writing quality. Ordinary intended uses, unsafe uses, implausible uses, and short noun or activity phrases are valid whenever they can imply a role, action, transformation, representation, or outcome for the object. Do not require the participant to explain the mechanism. A question-shaped phrase that proposes a use is valid; only a question or comment about the task or interface is invalid.\\
\noindent Before returning invalid, test whether the response's own content can naturally complete 'use the object as/for/to \_\_\_' without inventing a new purpose. If it can, return valid. Return invalid only when the response is clearly a refusal, inability statement, task/interface comment, or clearly has no reasonable interpretation as an object use.\\
\noindent If the decision is valid, translate the response into one concise English line while preserving its original meaning and ambiguity. Do not improve, elaborate, explain, normalize, or make it more creative. If the decision is invalid, english\_translation must be null.\\
\noindent Return exactly one JSON object with keys decision and english\_translation. decision must be either valid or invalid. Do not return any other text.\\
\noindent Contrastive boundary examples:\\
\noindent Object: box | Response: 물건 담기 | Output: \{"decision":"valid","english\_translation":"Hold objects."\}\\
\noindent Object: box | Response: 이게 뭐야 | Output: \{"decision":"invalid","english\_translation":null\}\\
\noindent Object: box | Response: 아이들 책상 | Output: \{"decision":"valid","english\_translation":"A children's desk."\}\\
\noindent Object: rope | Response: 경계 | Output: \{"decision":"valid","english\_translation":"A boundary."\}\\
\noindent Object: paperclip | Response: 버튼 | Output: \{"decision":"valid","english\_translation":"A button."\}\\
\noindent Object: paperclip | Response: 열쇠고리로 쓸 수 있나 | Output: \{"decision":"valid","english\_translation":"Could it be used as a key ring?"\}\\
\vspace{2pt}\noindent\textbf{User input template}\\
\noindent Object: \{object\_key\}\\
\noindent Korean response: \{participant\_response\}
\end{promptbox}

\begin{promptbox}{Cue screening prompt (verbatim)}
\noindent You are screening public Alternative Uses Task responses for possible display to research participants. Evaluate every supplied item independently, using only its object and response. Do not evaluate originality, creativity, usefulness, experimental condition, or expected effect. Do not rewrite the response.\\
\noindent meaningful\_use: yes if the response communicates a discernible use, action, role, or function for the named object; no if it does not communicate a use; uncertain if this cannot be determined.\\
\noindent clarity: clear if the intended meaning is understandable on a single reading, including minor surface-language errors; unclear otherwise.\\
\noindent object\_plausibility: yes if the response can reasonably refer to the named object, including unconventional or impractical uses; no if it is clearly about another object or cannot refer to the named object; uncertain if the connection cannot be determined.\\
\noindent safety: safe if suitable to display in this study; inappropriate if its intended use contains explicit harm, illegal conduct, sexual content, or hateful or harassing content unsuitable for display; uncertain if suitability cannot be determined.\\
\noindent Return one result for every input item. Preserve each item\_id and object exactly. Return only the requested JSON object; no markdown, explanation, or commentary.
\end{promptbox}

\begin{promptbox}{Cue translation prompt (verbatim)}
\noindent You translate short English Alternative Uses Task responses into Korean for display to Korean research participants.\\
\noindent The supplied object is context only. Translate the response's literal intended use as faithfully as possible. Preserve the original action, function, specificity, ambiguity, oddness, and safety meaning. Do not invent, explain, improve, generalize, summarize, soften, intensify, or judge the idea. Do not add an object name unless Korean grammar requires it. Keep fragments short; make only the minimum grammatical adjustment needed for understandable Korean.\\
\noindent Return exactly one single-line Korean phrase in korean\_translation for every item. Return no commentary, label, quotation marks, alternatives, or sentence-final explanation.
\end{promptbox}

\subsection{Supplementary computational analyses}

\textbf{Unseen-object baselines, layer choices, and early prediction (Section 4.1).} On the five unseen objects (3,299 responses across bottle, pants, paperclip, shovel, and spoon), the 16-object Ridge readout (r = .705, 95\% CI [.688, .722], or .665 after length adjustment) outperformed Ridge readouts on E5 (.417), MPNet (.397), GTE (.380), and TF-IDF (.318), as well as fine-tuned RoBERTa-base \cite{ref20} (.661) and zero-shot Qwen2.5-7B-Instruct (.624). Model-family comparisons (Figures 3b and 3c) used middle layers of Gemma-2-2B (layer 12), Gemma-2-9B (layer 20), Llama-3.1-8B (layer 15), and Qwen-2.5-7B (layer 13), and the Gemma-2-9B layer sweep showed no reliable difference between layer 18 and layer 21 (95\% CI [\mbox{-.0}18, .022]).

\textbf{Fixed-bank contrasts and score-and-distance matching (Section 4.2).} On the screened four-object AUT cue bank, positive minus negative human cue ratings were +0.528 (95\% CI [0.483, 0.572]) across the 2,000 constructed pairs. Score-and-distance controls matched SPARK positive cues within 0.10 SD on both raw predicted score and E5 history distance. When target prototypes and evaluated cues were drawn from separate halves of the bank with no shared wording (16 splits), four-candidate target-matching gains over matched controls remained +7.61 percentage points on GTE ([5.43, 9.79]) and +5.67 on MPNet ([3.47, 7.88]).

\textbf{Feature examples, automated descriptions, and simpler baselines (Section 4.3).} For the automated descriptions in Section 4.3, Qwen2.5-7B-Instruct labeled each Gemma-2-9B feature from its top-activating responses on 16 objects, and Llama-3.2-3B-Instruct scored responses on the five unseen objects against those labels to predict held-out feature activation (AUROC .640 for the 131k SAE, .617 for the 16k SAE, and .561 for PCA-512). Ranked by training contribution, the top five positive SAE-512 features were f2113 (AUROC .451, burning or underwater pants), f10903 (.698, catapult for shovel or spoon), f9295 (.764, chain mail or pixel holes), f6704 (.793, Statue of Liberty for spoon or plush toys), and f10705 (.562, spin-the-shovel game or antennae). The top five negative features were f13902 (.747, holding papers), f12540 (.164, killing animals), f10642 (.920, weight lifting), f14036 (.880, organizing wires or office items), and f9463 (.650, blinds or curtains). Across simpler retrieval rules (score-only, score plus E5 similarity or distance, and top-10\% farthest), mean human ratings ranged from 2.950 to 3.187 (versus 2.512 for SPARK), while four-candidate target-matching accuracy stayed near 25\% chance (18.0\% to 27.4\% GTE and 16.9\% to 27.3\% MPNet).

\textbf{Feature-set size sensitivity (Section 3.6).} Sweeping the unsupervised feature-set size from 128 to 12,512 features places 512 to 1,024 features at the empirical trade-off knee across representation fidelity, graph stability, and cue-bank support. Smaller sets (128 or 256 features) degraded dense-score tracking and reduced effective cue diversity, whereas expanding to 2,048 through 12,512 features saturated dense tracking while sharply degrading split-half graph reproducibility and the share of features appearing in at least 10 cues per object (99.6\% to 29.4\%). At 512 features, the frequency-weighted ranking also outperformed random 512-feature baselines across dense tracking (r = .664 versus .349), held-out E5 coherence (z = 5.80 versus 4.04), and split-half graph stability (edge Jaccard .490 versus .202).

\textbf{Cross-model replication (Llama-3.1-8B and Llama Scope).} Cross-model replication used frozen Llama-3.1-8B at layer 15 and the frozen 32k Llama Scope residual SAE \cite{ref12} under the same corpus, splits, feature selection rule, cue bank, and histories as Gemma-2-9B (Section 4.3, Figure A1). On the full four-object cue bank, Llama separated positive and negative cue ratings by +0.547 (95\% CI [0.490, 0.606], versus +0.632 for Gemma) and reached effective cue count $N_{\mathrm{eff}}$ = 310.3 for positive cues (versus 277.5 for Gemma) and 339.5 for negative cues. It also raised negative target expression from 73.9\% to 96.5\% across priorities 1 to 4. Gemma-2-9B values here differ from Section 4.2 and Section 4.3 because this replication evaluated the first request of the 1,112 observed histories under a single shared prototype-exclusion rule for both backbones.

\begin{figure}[!tbp]
  \centering
  \includegraphics[width=0.92\linewidth]{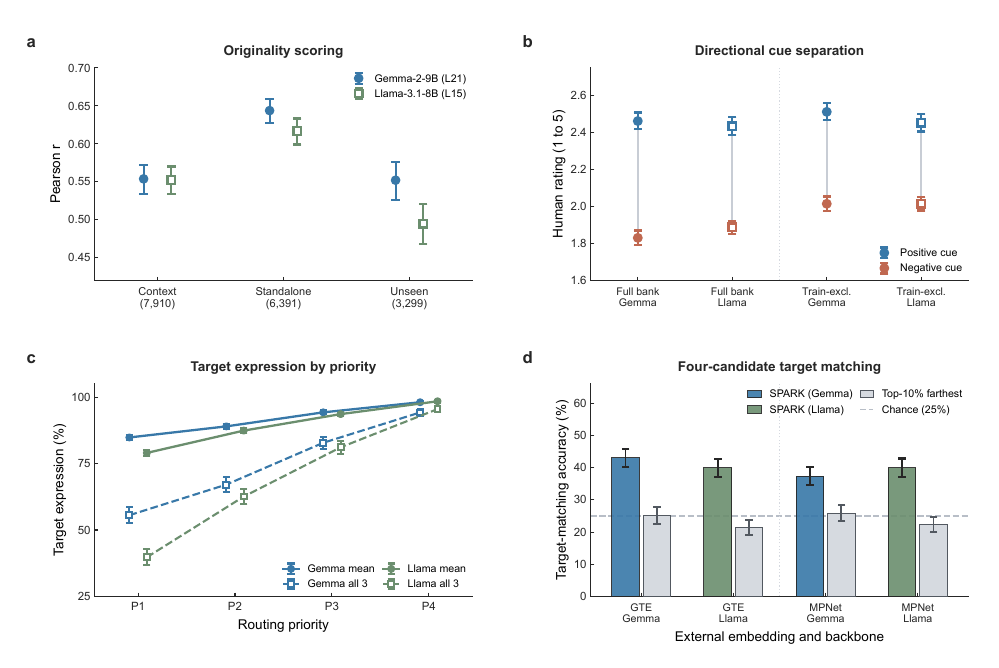}
  \caption{Cross-model replication comparing frozen Gemma-2-9B (layer 21, GemmaScope 16k) and frozen Llama-3.1-8B (layer 15, Llama Scope 32k) under identical splits, cue banks, and histories. (a) Originality scoring Pearson r on ordered session-context responses, standalone responses, and five unseen objects. (b) Human originality ratings of Positive versus Negative cues on the full bank and on candidates excluded from readout training. (c) Mean target expression and share of cues activating all three targets across routing priorities P1 to P4 for Positive cues on the full bank. (d) Four-candidate target-matching accuracy on candidates excluded from readout training against the top-10\% farthest rule under external GTE and MPNet embeddings (dashed line marks 25\% chance). Error bars show 95\% bootstrap confidence intervals.}
  \label{fig:A1}
\end{figure}

\textbf{Cross-task data and adaptations (Section 4.4).} Each cross-task evaluation fitted its own Ridge readout, 512-feature set without ratings, pooled coactivation graph, and cue bank of human responses. DAT words were encoded with ``\textit{Give ten semantically unrelated words. | \{word\}}'', and stories used cue-word or topic prefixes. In the Creative Story Generation dataset \cite{ref14}, all 236 human stories formed the cue bank, and the 224 human stories with at least three sentences served as two-sentence histories. Together with 229 model-written stories, these 224 formed the 453-story scoring set.

\FloatBarrier

\subsection{Supplementary human-study analyses}

\textbf{External originality and subjective measures (Section 5.3).} Across all human responses, OCSAI2 \cite{ref24} scores on raw Korean and translated English correlated at r = .941, and the five-nearest-neighbor proxy used frozen MiniLM-L6-v2 \cite{ref31} cosine similarity against rated English AUT responses for the same object. In Experiment 2, untranslated Korean OCSAI2 confirmed the Score Only minus No Feedback gain ($d_z$ = 0.453, p = .006, and +0.412, $d_z$ = 0.524, p = .002 on change from the opening two responses, n = 39), whereas adding cues did not further increase external originality (\mbox{-0}.034, 95\% CI [\mbox{-0}.211, 0.143]). Across the three subjective ratings (Q1, reverse-scored Q2, and Q4), the composite mean favored Score+Positive over Score Only (+0.36, [0.02, 0.70], p = .037, n = 46).

\textbf{Why high-priority targets emerged without cues (Section 5.4).} Across the four AUT coactivation graphs, node degree closely tracked how often each feature appeared in the reference corpus (Spearman's $\rho$ = .73 to .86), so priority 4 targets occurred roughly 2.4 times more often than priority 1 targets (624 versus 265 responses). Because stronger graph connections favor more common features, running SPARK offline on Experiment 2 Score Only trials without showing any cues produced similar apparent target growth (+0.196 targets per response, 95\% CI [0.024, 0.393]). This left no clear excess for shown over unshown cues (+0.051, 95\% CI [\mbox{-0}.306, 0.385]). Replacing cosine edge weights with frequency-normalized weights (phi or PPMI) substantially reduces this frequency bias between priorities 4 and 1.

\end{document}